\documentclass[10pt,twocolumn,letterpaper]{article}

\usepackage[pagenumbers]{cvpr}

\usepackage{cuted}
\makeatletter
\@ifpackageloaded{lineno}{%
  \RemoveFromHook{build/column/before}[lineno]%
  \AddToHook{build/column/after}{%
    \global\setbox\@outputbox\vbox to\ht\@outputbox{%
      \protected@write\@auxout{}{%
        \string\def\string\@LN@column{\if@firstcolumn1\else2\fi}%
      }%
      \unvbox\@outputbox
    }%
  }%
}{}
\makeatother

\usepackage{currfile}

\usepackage{caption}

\usepackage{pifont}
\usepackage{multirow}
\usepackage{microtype}

\definecolor{cvprblue}{rgb}{0.21,0.49,0.74}
\usepackage[pagebackref,breaklinks,colorlinks,allcolors=cvprblue]{hyperref}

\newcommand{\task}{video-based human identification}
\newcommand{\Task}{Video-based Human Identification from an Egocentric Perspective}
\newcommand{\dataset}{EgoHID}
\newcommand{\method}{UniFind}
\newcommand{\framework}{OpenHID}

\title{\vspace{-14pt}\dataset{}: \Task{}\vspace{-12pt}}

\author{Shiwen Cao$^{1,*}$\hspace{0.65em}Chuanfu Shen$^{2,*}$\hspace{0.65em}Zirui Zhou$^{1}$\hspace{0.65em}Lingfei Li$^{1}$\hspace{0.65em}Manuel J. Mar\'in-Jim\'enez$^{3}$\hspace{0.65em}Shiqi Yu$^{1,\dagger}$\\[1pt]
$^{1}$Southern University of Science and Technology\\
$^{2}$University of Electronic Science and Technology of China\hspace{1.2em}$^{3}$University of C\'ordoba\\
{\tt\small \{12532598, 12331257, 12532575\}@mail.sustech.edu.cn \quad yusq@sustech.edu.cn}\\[-2pt]
{\tt\small chuanfu.shen@uestc.edu.cn \quad mjmarin@uco.es}\\[-28pt]
}

\begin{document}
\maketitle
{\renewcommand{\thefootnote}{}\footnotetext{$^{*}$Equal contribution.\quad $^{\dagger}$Corresponding author.}}
\begin{strip}
\centering
\vspace{-6pt}
\includegraphics[width=0.90\linewidth]{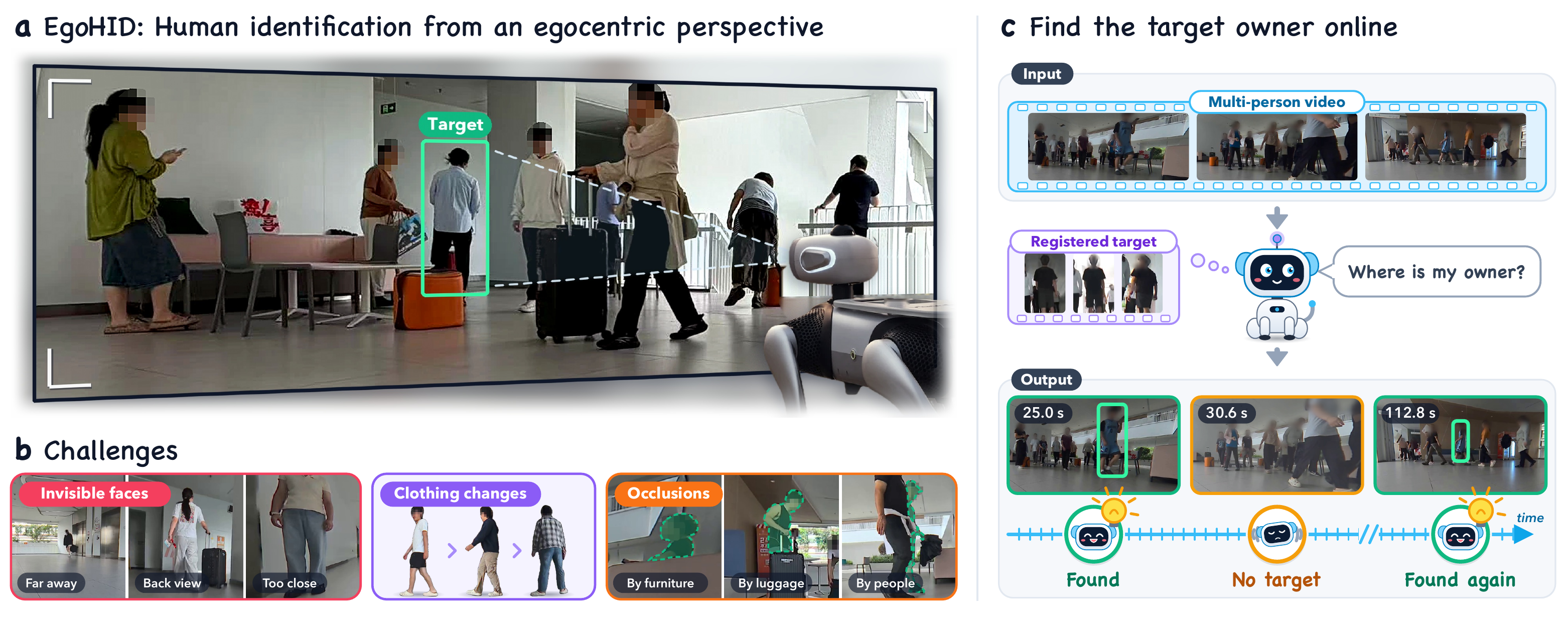}
\vspace{-8pt}
\captionsetup{hypcap=false}
\captionof{figure}{\textbf{Overview of \task{} from egocentric perspective.}
\textbf{(a)}~An embodied robot perceives crowds from a moving egocentric perspective to locate and identify its target user.
\textbf{(b)}~Three key challenges: \emph{invisible faces}, \emph{clothing changes}, and \emph{occlusions}.
\textbf{(c)}~Given a multi-person video and a registered target as input, the task outputs the target location or target absence at each frame. The released dataset leaves faces unprocessed; they are obscured only for display in this paper.}
\captionsetup{hypcap=true}
\label{fig:\currfilebase}%
\vspace{-10pt}
\end{strip}

\begin{abstract}
While human identification has traditionally focused on fixed-camera surveillance, the rise of embodied robots extends it to locating and identifying a target user online in crowds for daily companionship and service.
Perceiving crowds from a movable egocentric perspective brings three challenges: invisible faces, clothing changes, and frequent occlusions.
To address this scenario, image-based person search can locate and identify targets in multi-person images, but it relies on single-frame appearance and easily fails under these challenges.
Video-based human identification can overcome them by accumulating clothes-invariant shape and motion cues across frames.
However, existing video-based person ReID and gait recognition methods only match pre-cropped single-person clips and cannot locate targets in multi-person videos, since existing datasets only provide such pre-cropped clips and also leave how upstream tracking affects downstream identification unexplored.
We therefore study \emph{\task{}} from an egocentric perspective and collect the Egocentric Human Identification Dataset (\textbf{\dataset{}}), recorded by a quadruped robot and comprising $13.4$ hours of uncropped multi-person videos from 202 participants averaging $4.2$ outfits each, with $4.9$ million masks annotating both trajectories and cross-video identities.
To benchmark this task, we build an open-source platform \textbf{\framework{}}, supporting both image-based and video-based methods.
For video-based methods, a natural design is \emph{cascaded tracking and identification} after detection.
Since the upstream tracker relies only on short-term cues, it often switches trajectories and corrupts downstream identification; we therefore move to \emph{collaborative tracking and identification} and propose \textbf{\method{}}, where short-term tracking and long-term identification mutually assist each other.
Moreover, \method{} takes the whole frame as input, and since uniform patching leaves small person regions with insufficient information, we introduce \emph{Foveal Patch} to assign more patches to people and fewer to the background.
Extensive evaluations on \dataset{} demonstrate the effectiveness of video-based modeling and collaborative over cascaded tracking and identification, validating \method{} and highlighting the importance of studying \emph{\task{}}. Code and data will be released.
\end{abstract}

\section{Introduction}
\label{sec:intro}

\providecommand{\yes}{\textcolor{ForestGreen}{\ding{51}}}
\providecommand{\no}{\textcolor{BrickRed}{\ding{55}}}
\begin{table*}[t]
\centering\footnotesize\setlength{\tabcolsep}{5.8pt}
\renewcommand{\arraystretch}{0.82}
\caption{\textbf{Comparison with representative datasets across image-based and video-based human identification.}
\emph{Movable}: whether the capture device can move freely; \emph{Multi-person}: localizing the target in multi-person frames; \emph{Clothing change}: outfits differ across views or sessions; \emph{Leave \& Re-appear}: the target repeatedly leaves the view and re-appears later.
$^\dagger$Raw videos contain multiple people, but official ReID benchmarks evaluate pre-cropped boxes decoupled from tracking or detection.}
\vspace{-6pt}
\label{tab:datasets}
\begin{tabular}{@{}lllrrcccc@{}}
\toprule
Paradigm & Category & Dataset & IDs & Annotations & Movable & \shortstack{Multi-\\person} & \shortstack{Clothing\\change} & \shortstack{Leave \&\\Re-appear}\\
\midrule
\multirow{9}{*}{\textbf{Image-based}}
& \multirow{5}{*}{Image-based person ReID}
  & Market-1501~\cite{market1501} & 1,501 & 32.7K boxes & \no & \no & \no & \no\\
& & MSMT17~\cite{msmt17} & 4,101 & 126K boxes & \no & \no & \no & \no\\
& & PRCC~\cite{prcc} & 221 & 33.7K imgs & \no & \no & \yes & \no\\
& & LTCC~\cite{ltcc} & 152 & 17K imgs & \no & \no & \yes & \no\\
& & DeepChange~\cite{deepchange} & 1,121 & 178K boxes & \no & \no & \yes & \no\\
\cmidrule(l){2-9}
& \multirow{4}{*}{Person search}
  & CUHK-SYSU~\cite{oim} & 8,432 & 96K boxes & \yes & \yes & \no & \no\\
& & PRW~\cite{prw} & 932 & 43K boxes & \no & \yes & \no & \no\\
& & MovieNet-PS~\cite{movienetps} & 3,087 & 274K boxes & \yes & \yes & \yes & \no\\
& & PoseTrack21~\cite{posetrack21} & 5,474 & 429K boxes & \yes & \yes & \no & \no\\
\midrule
\multirow{13}{*}{\textbf{Video-based}}
& \multirow{7}{*}{Gait recog.}
  & CASIA-B~\cite{casiab} & 124 & 13.6K sequences & \no & \no & \yes & \no\\
& & OU-MVLP~\cite{oumvlp} & 10,307 & 259K sequences & \no & \no & \no & \no\\
& & GREW~\cite{grew} & 26,345 & 128.7K sequences & \no & \no & \yes & \no\\
& & Gait3D~\cite{gait3d} & 4,000 & 25.3K sequences & \no & \no & \no & \no\\
& & CCPG~\cite{ccpg} & 200 & 16.6K sequences & \no & \no & \yes & \no\\
& & SUSTech1K~\cite{sustech1k} & 1,050 & 25.2K sequences & \no & \no & \yes & \no\\
& & CCGR~\cite{ccgr} & 970 & 1.6M sequences & \no & \no & \yes & \no\\
\cmidrule(l){2-9}
& \multirow{5}{*}{Video-based person ReID}
  & MARS~\cite{mars} & 1,261 & 1.07M boxes & \no & \no & \no & \no\\
& & CCVID~\cite{ccvid} & 226 & 348K boxes & \no & \no & \yes & \no\\
& & MEVID~\cite{mevid} & 158 & 1.7M boxes & \no & \no & \yes & \no\\
& & CHIRLA~\cite{chirla} & 22 & 964K boxes (5.5\,h) & \no & \no$^\dagger$ & \yes & \yes\\
& & DetReIDX~\cite{detreidx} & 509 & 13M boxes & \no & \no$^\dagger$ & \yes & \no\\
\cmidrule(l){2-9}
& \textbf{Human identification} & \textbf{\dataset{}} & \textbf{202} & \textbf{4.92M masks (13.4\,h)} & \yes & \yes & \yes & \yes\\
\bottomrule
\end{tabular}
\vspace{-11pt}
\end{table*}

Traditionally, human identification has focused on security surveillance, where fixed cameras monitor scenes from stable viewpoints~\cite{market1501,prw,mars,grew}.
Today, as illustrated in \cref{fig:teaser}a, the rise of embodied robots extends it to new demands in daily companionship and personal service, requiring a robot to roam through crowds and continuously locate and identify its target user online~\cite{jrdb,omnitrack,tptbench}.
Unlike fixed cameras, an embodied robot perceives the world from a movable egocentric perspective while navigating through crowds, making human identification in this scenario challenging in three ways (\cref{fig:teaser}b).
First, moving views often capture people far away, from behind, or too close, leaving faces blurry or invisible.
Second, users naturally change clothes across sessions, causing large appearance variations.
Third, movements of robots and crowd cause the target to be frequently occluded or leave and re-enter the view.

To address this scenario, we first look to image-based human identification: while \emph{image-based person ReID}~\cite{market1501,msmt17,sbs,prcc,ltcc,reid3dshape} only matches pre-cropped boxes, \emph{person search}~\cite{oim,prw,qeeps,alignps,pstr,seas,movienetps,posetrack21} jointly locates and identifies targets across full multi-person images.
However, a single image only provides static appearance cues, which easily fail under the three challenges above.
Overcoming them requires moving to \emph{video-based human identification} to accumulate clothes-invariant shape and motion cues across frames.
In the video domain, \emph{video-based person ReID}~\cite{mars,ccvid,mevid} and \emph{gait recognition}~\cite{gei,gaitset,gaitpart,gaitgl,gaitnet,mtsgait,gaitbase,skeletongait,biggait,biggergait} extract temporal identity features across frames to handle clothing and view changes.
However, as shown in \cref{tab:datasets}, existing video datasets~\cite{casiab,grew,gait3d,ccpg,ccgr,mars,ccvid,mevid} only provide clean, pre-cropped single-person clips from fixed cameras, which causes these methods to only perform sequence matching without localization ability.
Moreover, because these datasets are built on the assumption of perfect upstream trajectories, no prior work studied how upstream tracking affects downstream identification, leaving real-world human identification performance in crowds unknown.

\begin{figure}[t]
  \centering
  \includegraphics[width=\linewidth]{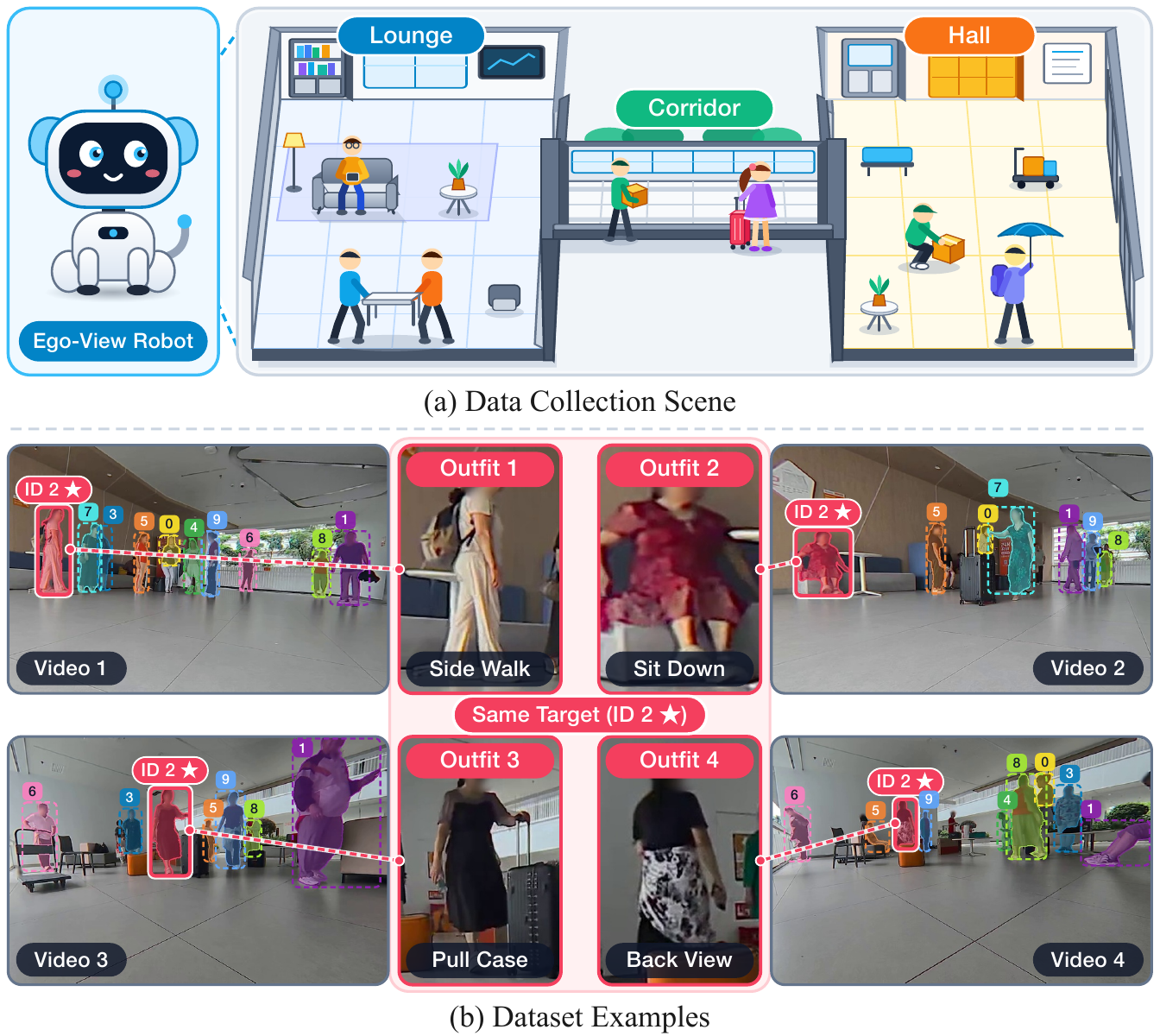}
  \vspace{-8pt}
  \caption{\textbf{Overview of the \dataset{} dataset.}
  \textbf{(a)}~\emph{Data collection scene:} a quadruped robot roams across the \emph{Lounge}, \emph{Corridor}, and \emph{Hall} among participants performing daily activities.
  \textbf{(b)}~\emph{Dataset examples:} multi-person frames (\emph{Videos~1--4}) with masks and boxes, and zoom-ins of the same target (\emph{ID~2}) across four outfits and poses.}
  \label{fig:dataset}
  \vspace{-10pt}
\end{figure}

We therefore study \emph{\task{}} from an egocentric perspective (\cref{fig:teaser}c): given a registered target sequence, a model needs to output the target's bounding box or target absence online at each frame of a multi-person query video.
To support this task and study how upstream tracking affects downstream identification, as shown in \cref{fig:dataset}, we collect the Egocentric Human Identification Dataset (\textbf{\dataset{}}) using a quadruped robot roaming through crowds.
Unlike prior pre-cropped datasets, \dataset{} provides uncropped multi-person videos where people frequently occlude each other and leave and re-enter the view; meanwhile, the robot's low-angle moving view leaves $86.4\%$ of person observations without a usable face, and each participant is recorded across multiple videos in different outfits, averaging $4.2$ outfits per person with each outfit appearing in only one video.
In total, \dataset{} comprises $13.4$ hours of multi-person videos from 202 participants with $4.9$ million annotated masks covering both within-video trajectories and cross-video identities.

To benchmark this task, we build an open-source platform \textbf{\framework{}}, supporting both image-based methods~\cite{sbs,pstr,seas} and video-based methods.
For video-based methods, a natural design is \emph{cascaded tracking and identification}, which chains an upstream tracker~\cite{bytetrack,botsort,tracktrack} after detection~\cite{yolox} to form trajectories for a downstream identifier~\cite{ccvid,biggergait}.
However, in such cascaded pipelines, upstream trackers only use bounding-box priors~\cite{bytetrack} or traditional short-term ReID appearance features~\cite{botsort,tracktrack} without long-term identity cues, easily switching trajectories under occlusions or similar clothing; in turn, downstream identification aggregates features over these corrupted trajectories, mixing different identities and causing identification to fail.
To solve this problem, we move to \emph{collaborative tracking and identification} and propose \textbf{\method{}}, which fuses short-term box and appearance priors with long-term identity cues so that upstream tracking and downstream identification mutually assist each other.
Moreover, \method{} takes the whole frame as input rather than separate person crops, where uniform patching leaves small person regions with insufficient information.
We therefore introduce \emph{Foveal Patch} to assign more patches to people and fewer to the background, and use teacher-student self-distillation~\cite{dinov2} to adapt the backbone.

Our main contributions are summarized as follows:
\begin{itemize}[leftmargin=*,nosep,topsep=2pt]
  \item \textbf{Dataset:} We study \emph{\task{}} and collect \textbf{\dataset{}}, a $13.4$-hour egocentric quadruped-robot dataset of 202 participants averaging $4.2$ outfits each, with 4.9 millions of annotated masks.
  \item \textbf{Platform:} We build \textbf{\framework{}}, an open-source platform fairly comparing both \emph{image-based} and \emph{video-based} human identification methods on this task.
  \item \textbf{Method:} Moving from \emph{cascaded} to \emph{collaborative tracking and identification}, we propose \textbf{\method{}}, which fuses short-term box and appearance priors with long-term identity cues, alongside \emph{Foveal Patch} to enrich person information on whole-frame inputs.
\end{itemize}

\section{Related Work}
\label{sec:related}
\label{sec:related:image}
\label{sec:related:video}

\noindent\textbf{From image-based to video-based human identification.}
\begin{figure*}[t]
  \centering
  \includegraphics[width=0.95\linewidth]{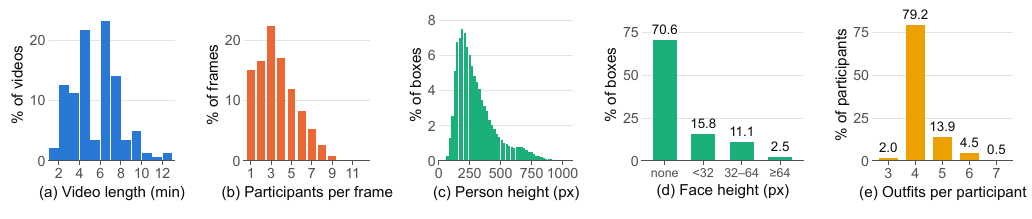}
  \vspace{-8pt}
  \caption{\textbf{Statistical distributions of \dataset{}:}
  \textbf{(a)}~video length (mean $5.6\,\text{min}$),
  \textbf{(b)}~annotated participants per frame (mean $3.6$),
  \textbf{(c)}~person bounding-box height (median $258\,\text{px}$),
  \textbf{(d)}~detected face height~\cite{scrfd}, where \emph{none} indicates that no face is detected, and
  \textbf{(e)}~outfits per participant (mean $4.2$).}
  \label{fig:stats}
  \vspace{-12pt}
\end{figure*}
Image-based human identification identifies people from single frames, evolving from cropped-box matching to full-frame localization and identification.
\emph{Image-based person ReID} matches pre-cropped person images across cameras~\cite{reidsurvey}: early studies assumed consistent clothing~\cite{cuhk03,market1501,msmt17} and progressed from hand-crafted descriptors~\cite{elf,lomo} and CNNs~\cite{pcb,bot,sbs} to transformers~\cite{transreid}, vision-language models~\cite{clipreid}, and human-centric pre-training~\cite{solider}, while later works extended matching to clothes-changing scenarios~\cite{prcc,ltcc,deepchange,reid3dshape,csci}.
To remove the reliance on pre-cropped boxes, \emph{person search} extends identification to uncropped scene images by jointly performing detection and identification~\cite{oim,prw,psm,movienetps,posetrack21}.

However, a single image provides only static appearance cues, which become unreliable when outfits change or when faces and bodies are blurred or occluded.
To leverage temporal motion and shape cues across frames, research has shifted to \emph{video-based human identification}.
In \emph{gait recognition}, benchmarks expanded from constrained in-the-lab datasets---covering multi-view walking~\cite{casiab,oumvlp,avamvg} as well as clothing, carrying, and sensor variations~\cite{ccpg,sustech1k,ccgr,lrgait}---to unconstrained in-the-wild benchmarks~\cite{resgait,grew,gait3d}, with models evolving from template matching~\cite{gei,geinet,wu2017gait} to sequence and representation learning models~\cite{gaitset,gaitpart,gaitgl,mtsgait,gaitbase,ugaitnet,attengait,gaitjepa,deepgaitv2,gaitssb,gaiteditor,parsinggait,skeletongait,xgait,opengait,multigait,foundationgait,unicrossgait,sgcrossgait,hypergait,lifelonggait}.
Similarly, \emph{video-based person ReID} progressed from same-clothes tracklets~\cite{mars} to clothes-changing~\cite{ccvid,mevid,chirla} and cross-platform or long-range benchmarks~\cite{agvpreid,briar,briar2,detreidx} and identification models~\cite{farsight,farsight2,mojo,sapiensid2}, yet both gait recognition and video-based person ReID mainly match pre-cropped single-person sequences.
While full-frame video-based person ReID~\cite{ffprid} and synthetic video person search~\cite{mtavps} operate on uncropped frames, both still query with a single static image under consistent clothing.
Closer to embodied scenarios, \textbf{TPT-Bench}~\cite{tptbench} benchmarks robot-egocentric \emph{target person tracking} methods~\cite{carpeid,rpfreid} that incorporate ReID and in-sequence outfit changes for long-term following.
In TPT-Bench, the appearance and location information from the first-frame annotation makes tracking the target easier, whereas our human identification task must find the target solely from identity cues without any location prior.

Overall, as compared in \cref{tab:datasets}, existing datasets cannot support our video-based human identification task: image-based benchmarks lack temporal motion cues to handle clothing changes, while video-based benchmarks only provide pre-cropped single-person clips from fixed cameras and cannot evaluate target localization in crowds.
In contrast, our \textbf{\dataset{}} is recorded by a freely moving robot in multi-person scenes, enabling this task under realistic challenges where targets change clothes across videos and frequently leave and re-enter the view.

\smallskip\noindent\textbf{From cascaded to collaborative paradigms.}
\label{sec:related:fusion}
Across human-centric vision tasks, early methods typically chain upstream and downstream modules into \emph{cascaded} pipelines, where upstream errors propagate to downstream stages, motivating a shift toward \emph{collaborative} paradigms that couple both tasks.
For instance, \emph{person search} has evolved from running an independent detector before a separate ReID model~\cite{prw,mgts} to unifying detection and identification in a single network~\cite{oim,qeeps,seqnet,alignps,pstr,coat,seas,diffps,fslora}.
\emph{Gait recognition} has similarly moved away from relying on external segmentation or pose extractors~\cite{gaitset,gaitbase}, adopting end-to-end training~\cite{gaitedge} or learning gait features directly from RGB frames~\cite{gaitnet,biggait,denoisinggait,biggergait} to avoid upstream preprocessing errors.
Meanwhile, \emph{multi-object tracking} has progressed from associating pre-detected boxes via motion priors~\cite{sort,bytetrack,ocsort} or off-the-shelf ReID features~\cite{deepsort,botsort,hybridsort,tracktrack} to jointly modeling detection and temporal association~\cite{fairmot,motr,memotr,motip}.
Yet for \emph{video-based human identification}, prior benchmarks only provide clean, pre-cropped tracklets, leaving the upstream-downstream relationship between tracking and identification unexplored.
When identifying targets in uncropped multi-person videos, simply chaining an upstream tracker with a downstream identifier easily suffers from trajectory switches due to the lack of long-term identity cues; we therefore move from \emph{cascaded} to \emph{collaborative tracking and identification} with \method{}, fusing short-term box and appearance priors with long-term identity cues so that both tasks mutually assist each other.

\section{Task and Dataset}
\label{sec:dataset}

\subsection{Task Description}
\label{sec:dataset:task}

In \emph{\task{}} from an egocentric perspective, we select a registered sequence $E$ of the target person and take an uncropped multi-person video $V$ as input.
At each frame $t$ of $V$, operating \emph{online} using only frames observed up to $t$, a model needs to make an immediate decision on whether the target person appears in the frame: if the target appears, it outputs the target's bounding box $\hat{b}_t$; if the target does not appear, it outputs nothing, denoted as $\varnothing$.

\subsection{The \dataset{} Dataset}
\label{sec:dataset:collect}

\noindent\textbf{Collection and scene design.}
As shown in \cref{fig:dataset}a, \dataset{} was recorded in a semi-open area spanning a \emph{Lounge}, a narrow \emph{Corridor}, and a \emph{Hall} furnished with sofas, tables, and chairs.
In each recording, 1 to 12 participants moved freely across the three zones and performed diverse daily activities with various props.
As illustrated in \cref{fig:dataset}b, each participant was recorded multiple times in different outfits, averaging $4.2$ outfits per person with each outfit appearing in only one video.
While participants moved around, an operator steered a Vita Dynamics quadruped robot through the crowd to record undistorted $1920{\times}1080$ video at $30\,\text{fps}$ from its onboard fisheye camera at $0.8\,\text{m}$ height.

\smallskip\noindent\textbf{Data statistics.}
\label{sec:dataset:stats}
\label{sec:dataset:annot}
Using SAM~3~\cite{sam3}, we annotated 4.9 millions of person masks with identity and outfit labels across totally $13.4$ hours from 202 participants.
As shown in \cref{fig:stats}a--b, videos average $5.6\,\text{min}$ in length and $3.6$ participants per frame, with multiple participants appearing together in $85.0\%$ of frames.
Meanwhile, \cref{fig:stats}c--e show that person box height varies widely around a median of $258\,\text{px}$, $86.4\%$ of instances lack a usable face, and participants wear an average of $4.2$ outfits across recordings.

\smallskip\noindent\textbf{Ethics and privacy.}
This study received approval from Institutional Review Board (IRB) for data collection and usage.
All participants were consenting adults who provided written informed consent for recording and non-commercial academic release, and all identities in \dataset{} are anonymized with numerical IDs.

\smallskip\noindent\textbf{Evaluation protocol and metrics.}
\label{sec:dataset:eval}
We split the 202 participants evenly into 101 identities for training and the other 101 identities for testing.
For each test identity, we select a continuous clip with clear visibility from one of their videos as the registered sequence $E$.
Using $E$, we set up two test categories: \emph{Same-clothes} tests on the rest of $E$'s video after excluding a buffer around $E$, forming 101 test cases; and \emph{Clothes-change} tests on each of the target's other videos recorded in different outfits, forming 319 test cases, for a total of 420 test cases.

At each frame, a predicted box $\hat{b}_t$ is considered correct if it matches the target's ground-truth box with $\text{IoU}\ge 0.3$, and incorrect otherwise.
On the \emph{Same-clothes}, \emph{Clothes-change}, and \emph{Overall} test sets, since online deployment requires making an immediate box-or-absence decision at each frame under a fixed operating threshold, we adopt \emph{F1-score} ($F_1$) to evaluate online decision accuracy---jointly reflecting the ability~\cite{opensetbio} to locate the target and reject distractors or target absence---and \emph{Average Precision} ($\text{AP}$) to evaluate threshold-independent ranking quality across all confidence levels.

\section{The \framework{} Framework and Method}
\label{sec:method}

\begin{figure}[t]
  \centering
  \includegraphics[width=\linewidth]{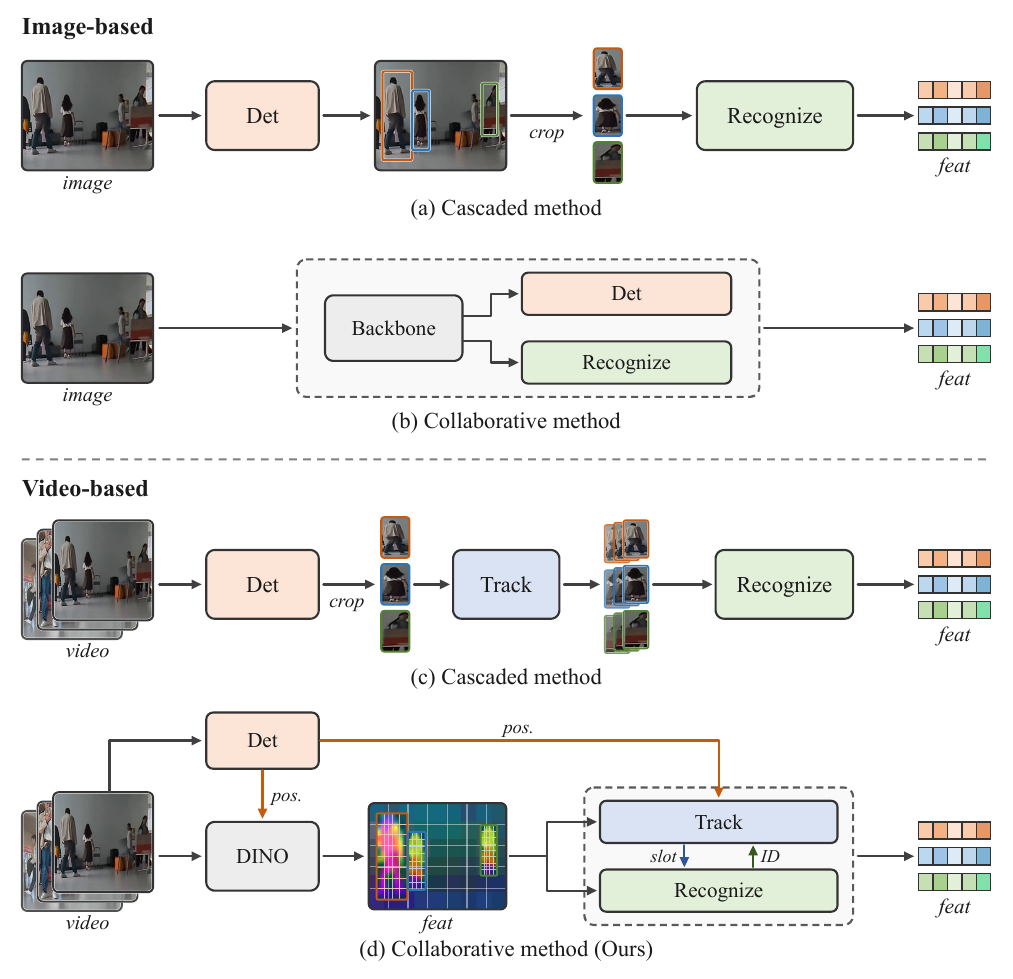}
  \vspace{-8pt}
  \caption{\textbf{Comparison of four paradigms supported in \framework{}.}
  \emph{Image-based (a\&b)}: \emph{cascaded} detection and identification on cropped boxes vs.\ \emph{collaborative} joint detection and identification.
  \emph{Video-based (c\&d)}: \emph{cascaded} detection, tracking, and sequence identification on cropped tracklets vs.\ our \emph{collaborative} \method{} that encodes the whole frame using detector position cues (\emph{pos.}) and couples tracking and identification.}
  \label{fig:paradigm}
  \vspace{-10pt}
\end{figure}

Existing codebases only support either single-image person search or cropped-sequence matching, and cannot directly evaluate \task{}.
We therefore build the open-source platform \textbf{\framework{}} to unify training and evaluation for both image-based and video-based methods, and to study the upstream-downstream relationship between tracking and identification with our \textbf{\method{}}.

\subsection{Design principles and supported paradigms}
\label{sec:method:design}
\label{sec:method:existing}

As illustrated in \cref{fig:paradigm}, \framework{} supports both image-based and video-based human identification methods.
For image-based methods, it supports \emph{cascaded} pipelines combining person detection (Faster R-CNN~\cite{fasterrcnn}, D-FINE~\cite{dfine}, or YOLOX~\cite{yolox}) and SBS~\cite{sbs} identification, as well as \emph{collaborative} person search models PSTR~\cite{pstr} and SEAS~\cite{seas}.
For video-based methods, it supports \emph{cascaded} pipelines that chain detection, online tracking with ByteTrack~\cite{bytetrack}, BoT-SORT~\cite{botsort}, or TrackTrack~\cite{tracktrack}, and sequence identification with CAL~\cite{ccvid} or BiggerGait~\cite{biggergait}, as well as our \emph{collaborative} \method{} that pairs shared detector boxes with a collaborative tracking and identification module.
Across all methods, \framework{} provides a unified pipeline for data formatting, model training, and online evaluation.

\subsection{Our video method \method{}}
\label{sec:method:ours}

\begin{figure*}[t]
  \centering
  \includegraphics[width=0.95\linewidth]{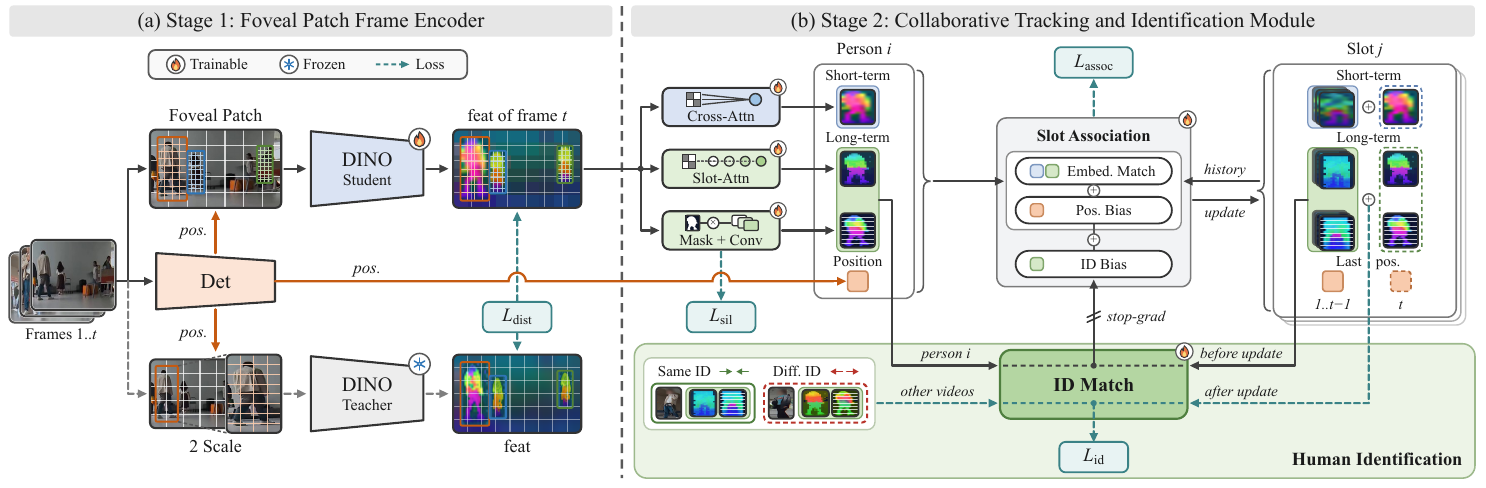}
  \vspace{-9pt}
  \caption{\textbf{Overview of our collaborative video method (\method{}).} \textbf{(a) Stage 1:}~Given detector boxes (\emph{pos.}), the frame encoder samples multi-scale \emph{Foveal Patch} tokens and encodes the whole frame in one DINOv2 pass, adapted via teacher--student self-distillation. \textbf{(b) Stage 2:}~With Stage 1 frozen, the module reads out short-term and long-term features for each person. \emph{Slot Association} links person $i$ to slot $j$ and updates it; \emph{ID Match} on long-term features gives the \emph{ID Bias} before the update and identifies slots across videos after it.}
  \label{fig:method}
  \vspace{-12pt}
\end{figure*}

As shown in \cref{fig:method}, given shared detector boxes, \method{} consists of a \emph{frame encoder} that samples multi-scale tokens to encode the whole frame in one pass, and a \emph{collaborative tracking and identification module} that fuses short-term box and appearance priors with long-term identity cues so that tracking and identification mutually assist each other.

\begin{figure}[!b]
  \centering
  \includegraphics[width=\linewidth]{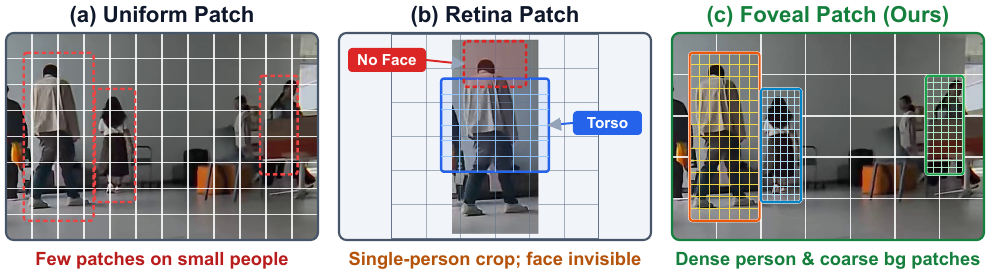}
  \vspace{-8pt}
  \caption{\textbf{Comparison of patching strategies.}
  \textbf{(a)}~\emph{Uniform Patch} leaves small people with too few patches.
  \textbf{(b)}~\emph{Retina Patch}~\cite{sapiensid} operates on single-person crops and relies on face and torso ROIs, whereas faces are often invisible in egocentric crowds.
  \textbf{(c)}~Our \emph{Foveal Patch} directly uses detected person boxes to assign dense patches to people and coarse patches to the background.}
  \label{fig:patch}
  \vspace{-4pt}
\end{figure}

\noindent\textbf{Foveal Patch frame encoder.}
Standard ViTs divide an image into a uniform grid of patches.
In uncropped multi-person frames, people appear at widely varying distances, so uniform patching leaves small person regions with too few patches to capture fine body details.
In SapiensID~\cite{sapiensid}, \emph{Retina Patch} addresses scale variation in single-person images by dynamically assigning more patches to keypoint-defined face and torso regions while keeping a consistent number of patches per region.
However, as compared in \cref{fig:patch}, \emph{Retina Patch} only processes a single cropped person and relies on facial keypoints, whereas in our egocentric scenes multiple people appear together and faces are frequently invisible.
Inspired by its multi-scale design, we propose \emph{Foveal Patch} for uncropped multi-person frames: it directly uses detected person boxes to assign denser patches to human regions for fine-grained representation, while using larger patches on the background to avoid increasing computational cost.
Specifically, the bounding box of each person $i$ with size $w_i{\times}h_i$ is divided into $R{\times}C_i$ square patches with $R{=}16$ rows and $C_i{=}\mathrm{round}(R w_i/h_i)$ columns, ensuring that every person is covered by a consistent number of vertical patches regardless of distance, whereas the remaining background is divided into coarse patches of $c{\times}c$ pixels with $c{=}40$.
All person and background patches are then resized to the standard ViT patch size of $p{\times}p$ with $p{=}14$, added with position, scale, and ownership embeddings, and encoded together in a single pass of DINOv2~\cite{dinov2}.

Furthermore, whereas SapiensID trains its backbone from scratch on large-scale labeled datasets, we adapt the uniform-grid pretrained DINOv2 to mixed-scale patches without identity labels~\cite{flexivit,clipself} via teacher-student self-distillation.
We equip DINOv2 with LoRA~\cite{lora} as a student and distill it from the frozen DINOv2 teacher operating on uniform grids at 2 scales: the teacher encodes the resized whole frame to supervise background tokens, and encodes each person region at matching patch resolution to supervise person tokens.
With $d_k = 1 - \cos(x_k,\hat{x}_k)$ between student token $x_k$ and teacher target $\hat{x}_k$, the self-distillation loss is
\begin{equation}
  \mathcal{L}_\text{dist}
  = \frac{1}{|K_0|}\!\sum_{k\in K_0}\! d_k
  + \frac{1}{|K_+|}\!\sum_{k\in K_+}\! d_k
  + \frac{1}{M}\!\sum_{i=1}^{M}\! \bar{d}_i,
  \label{eq:dist}
\end{equation}
where $K_0$ and $K_+$ index background and person tokens, and $\bar{d}_i$ is the cosine distance between the mean tokens of each of the $M$ detected persons; the frame encoder is then frozen.

\begin{table*}[t]
  \centering
  \footnotesize
  \setlength{\tabcolsep}{5.0pt}
  \renewcommand{\arraystretch}{0.76}
  \caption{\textbf{Main benchmark results on the \dataset{} test set.}
  \emph{Params} and \emph{FLOPs} denote total inference parameters and mean per-frame FLOPs.
  The best and second-best results are shown in \textbf{bold} and \underline{underlined}, respectively.}
  \vspace{-8pt}
  \label{tab:main}
  \begin{tabular}{@{}llllccccccrr@{}}
    \toprule
    & & & & \multicolumn{2}{c}{Clothes-change} & \multicolumn{2}{c}{Same-clothes} & \multicolumn{2}{c}{Overall} & & \\
    \cmidrule(lr){5-6} \cmidrule(lr){7-8} \cmidrule(lr){9-10}
    Paradigm & Detector & Tracker & Identifier & $F_1\,{\uparrow}$ & $\text{AP}\,{\uparrow}$ & $F_1\,{\uparrow}$ & $\text{AP}\,{\uparrow}$ & $F_1\,{\uparrow}$ & $\text{AP}\,{\uparrow}$ & Params (M) & FLOPs (G) \\
    \midrule
    \multirow{7}{*}{\textbf{Image-based}}
      & \multicolumn{11}{l}{\emph{Cascaded}} \\
      & Faster R-CNN~\cite{fasterrcnn} & -- & SBS~\cite{sbs} & 36.3 & 37.2 & 79.7 & 78.6 & 49.2 & 49.0 & 67.2 & 240.2 \\
      & D-FINE~\cite{dfine} & -- & SBS~\cite{sbs} & 36.5 & 37.2 & \underline{80.1} & 79.4 & 49.5 & 49.3 & 87.0 & 136.5 \\
      & YOLOX~\cite{yolox} & -- & SBS~\cite{sbs} & 36.0 & 37.9 & \underline{80.1} & 78.7 & 49.2 & 49.6 & 124.4 & 425.9 \\
    \cmidrule(l){2-12}
      & \multicolumn{11}{l}{\emph{Collaborative}} \\
      & PSTR~\cite{pstr} & -- & PSTR~\cite{pstr} & 27.3 & 45.2 & 77.6 & 80.9 & 42.9 & 54.8 & 29.9 & 206.4 \\
      & SEAS~\cite{seas} & -- & SEAS~\cite{seas} & 39.3 & 43.9 & \textbf{82.6} & 82.4 & 52.6 & 54.4 & 140.4 & 827.0 \\
    \midrule
    \multirow{9}{*}{\textbf{Video-based}}
      & \multicolumn{11}{l}{\emph{Cascaded}} \\
      & \multirow{6}{*}{YOLOX~\cite{yolox}} & \multirow{2}{*}{ByteTrack~\cite{bytetrack}} & CAL~\cite{ccvid} & 44.2 & 33.0 & 63.9 & 64.3 & 49.3 & 41.5 & 122.5 & 410.0 \\
      & &  & BiggerGait~\cite{biggergait} & 47.6 & 39.9 & 68.1 & 67.4 & 53.2 & 47.1 & 231.2 & 562.0 \\[1pt]
      & & \multirow{2}{*}{BoT-SORT~\cite{botsort}} & CAL~\cite{ccvid} & 50.8 & 43.0 & 72.3 & 79.6 & 56.4 & 52.9 & 147.9 & 437.6 \\
      & &  & BiggerGait~\cite{biggergait} & 55.6 & 52.0 & 78.1 & 81.8 & 61.7 & 59.7 & 256.6 & 599.8 \\[1pt]
      & & \multirow{2}{*}{TrackTrack~\cite{tracktrack}} & CAL~\cite{ccvid} & 52.5 & 46.2 & 72.9 & \underline{82.8} & 57.7 & 56.1 & 147.9 & 445.9 \\
      & &  & BiggerGait~\cite{biggergait} & \underline{57.6} & \underline{55.0} & \underline{80.1} & \textbf{83.7} & \underline{63.6} & \underline{62.4} & 256.6 & 604.8 \\
    \cmidrule(l){2-12}
      & \multicolumn{11}{l}{\emph{Collaborative}} \\
      & YOLOX~\cite{yolox} & \multicolumn{2}{c}{\textbf{\method{} (Ours)}} & \textbf{63.1} & \textbf{59.4} & 78.7 & 77.4 & \textbf{67.2} & \textbf{63.7} & 137.7 & 463.4 \\
    \bottomrule
  \end{tabular}

  \vspace{5pt}
  \includegraphics[width=0.98\linewidth]{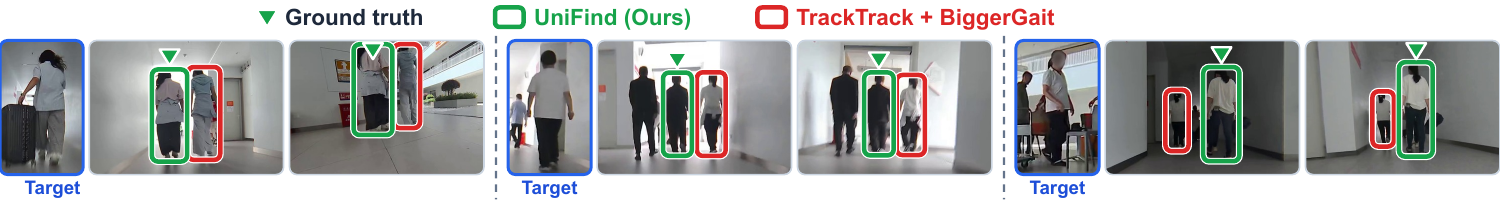}
  \vspace{-7pt}
  \captionof{figure}{\textbf{Clothes-change examples.} \method{} is robust to similarly dressed people, whereas the cascaded method is not.}
  \label{fig:clothes}
  \vspace{-14pt}
\end{table*}

\smallskip\noindent\textbf{Collaborative tracking and identification module.}
In cascaded tracking and identification, existing trackers rely only on bounding-box priors or short-term appearance features without long-term identity cues, easily switching trajectories under occlusion or similar clothing and corrupting downstream identification.
Our module instead couples both tasks: for each detected person $i$, it reads out a short-term feature $s_i \in \mathbb{R}^d$ ($d{=}256$) via one cross-attention query and a long-term identity feature $l_i$ from two branches.
The first branch captures appearance: four queries compete for whole-frame tokens as in Slot Attention~\cite{slotattention} with a learned spatial bias, attending to different tokens rather than averaging all into one vector ($\mathbb{R}^{4d}$).
Since such pooling discards where tokens lie on the body, the second branch captures body shape as in gait recognition~\cite{gaitbase,biggait}: person $i$'s tokens are weighted by a predicted silhouette on a body-aligned $32{\times}16$ grid, then passed through two $3{\times}3$ convolutions and 8-strip pooling ($\mathbb{R}^{4d}$).
The module maintains $N{=}32$ \emph{track slots}~\cite{memotr,motip}: when person $i$ is assigned to slot $j$, slot $j$ updates its last box position $\bar{b}_j$ (\emph{Last pos.}) and age $\Delta t_j$, aggregates a $3\,\text{s}$ buffer of short-term features via attention into the slot short-term feature $S_j \in \mathbb{R}^d$, and updates its long-term identity feature $I_j$ via confidence-weighted attention pooling and temporal max pooling~\cite{gaitbase} over the two branches of $l_i$.

At step $t$, detections and active slots embed their short-term and long-term features via linear projection and single-layer self-attention as $p_i = \mathrm{SA}_p(W_p[s_i; l_i]) \in \mathbb{R}^d$ and $z_j = \mathrm{SA}_z(W_z[S_j; I_j]) \in \mathbb{R}^d$.
For \emph{slot association}, person $i$ is matched to an active slot $j$, a new slot, or background by combining embedding matching (\emph{Embed.\ Match}) with long-term identity (\emph{ID Bias}) and position (\emph{Pos.\ Bias}) biases:
\begin{equation}
  a_{ij}
  = \frac{p_i \cdot z_j}{\sqrt{d}}
  + h(\hat{\sigma}_{ij},\Delta t_j)
  + g(b_i,\bar{b}_j,\Delta t_j),
  \label{eq:assoc}
\end{equation}
where $h$ and $g$ are 2-layer MLPs encoding the long-term identity similarity $\hat{\sigma}_{ij} = \sigma(l_i, I_j)$ between person $i$'s current $l_i$ and slot $j$'s accumulated $I_j$, and the relative box geometry between $b_i$ and $\bar{b}_j$ over $\Delta t_j$, reconnecting tracks across look-alike outfits and occlusions longer than $3\,\text{s}$.

For identification, the registered sequence $E$ is processed by the same module; the slot receiving the majority of detections that match the given target boxes with $\text{IoU} \ge 0.5$ provides the target's long-term identity feature $R$, and each active slot $j$ in the query video is scored against $R$ via:
\begin{equation}
  \sigma(I_j,R)
  = \sum\nolimits_{w}\big(e^{\alpha_w}\cos(I_j^w,R^w) - \beta_w\big),
  \label{eq:score}
\end{equation}
with learned $\alpha_w$ and rejection margin $\beta_w$ per branch $w$.

\smallskip\noindent\textbf{Training.}
Each training group samples four clips of one person across four videos in four outfits with co-present people.
Tracking is trained with $\mathcal{L}_\text{assoc}$, which combines cross-entropy over \cref{eq:assoc}~\cite{motr,motip} with an unlikelihood penalty~\cite{unlikelihood} on wrong-ID slots, while detaching $l_i, I_j,$ and $\hat{\sigma}_{ij}$ so tracking gradients do not alter clothes-invariant features.
For identification, each active slot $j$ serves as an anchor; let $C_j$ be all active slots across the batch at that step excluding same-person slots from the same video, and $P_j \subseteq C_j$ be the subset sharing slot $j$'s identity in other videos.
For one third of anchors, we drop $P_j$ from $C_j$ so that $P_j = \varnothing$, supervising open-set rejection~\cite{opensetbio} against logit $0$:
\begin{equation}
  \mathcal{L}_\text{id}
  = -\sum_{w}\log \frac{\mathbb{I}[P_j=\varnothing] + \sum_{k\in P_j} e^{s^w_{jk}}}
            {1 + \sum_{k\in C_j} e^{s^w_{jk}}},
  \label{eq:id}
\end{equation}
where $s^w_{jk} = e^{\alpha_w}\cos(I^w_j, I^w_k) - \beta_w$.
After 500 warm-up steps on ground-truth track histories, half the groups are tracked by the model itself so identification adapts to online tracking errors, and the total loss is $\mathcal{L}_\text{assoc} + \mathcal{L}_\text{id} + \mathcal{L}_\text{sil}$ with binary cross-entropy $\mathcal{L}_\text{sil}$ for silhouette prediction.

\section{Experiments}
\label{sec:exp}

\subsection{Implementation and evaluation setup}
\label{sec:exp:setup}

All models are trained on the \dataset{} training set via \framework{}, referring to their official training settings.
\textbf{Shared detector:} YOLOX-X~\cite{yolox} serves as the shared detector across detection-based baselines and our method; SBS is also evaluated with Faster R-CNN~\cite{fasterrcnn} and D-FINE-X~\cite{dfine}.
\textbf{Image-based methods:} We evaluate pairing each detector with SBS~\cite{sbs} as well as two collaborative person search models, PSTR~\cite{pstr} and SEAS~\cite{seas}.
\textbf{Video-based cascaded methods:} We pair three online trackers, ByteTrack~\cite{bytetrack}, BoT-SORT~\cite{botsort}, and TrackTrack~\cite{tracktrack}, with two sequence identifiers, CAL~\cite{ccvid} and BiggerGait~\cite{biggergait}, where BoT-SORT and TrackTrack share the trained SBS model for appearance features.
\textbf{Our collaborative \method{}:} Using a pretrained DINOv2-S~\cite{dinov2} backbone, we first train the frame encoder with rank-16 LoRA~\cite{lora} for 1,500 iterations and freeze it, then train the collaborative tracking and identification module for 3,000 iterations with 48 four-clip groups per iteration, where the identification branch is trained for the first 1,300 iterations and then frozen while tracking continues to 3,000 iterations.
\textbf{Online inference threshold:} At each frame, a model takes the candidate person with the highest similarity score; if this score exceeds a threshold $\tau$, the model outputs that person's box as the target, and otherwise outputs $\varnothing$ to indicate the target is not in view. For each method, $\tau$ is set to the value that maximizes $F_1$ on the training set.

\begin{table}[!b]
  \centering
  \caption{\textbf{Ablation on input representations} for \method{} on the \dataset{} test set.}
  \vspace{-5pt}
  \label{tab:ablation_input}
  \setlength{\tabcolsep}{3.8pt}
  \footnotesize
  \resizebox{\linewidth}{!}{%
  \begin{tabular}{@{}lcccccc@{}}
    \toprule
    & \multicolumn{2}{c}{Same-clothes} & \multicolumn{2}{c}{Clothes-change} & \multicolumn{2}{c}{Overall} \\
    \cmidrule(lr){2-3} \cmidrule(lr){4-5} \cmidrule(lr){6-7}
    Input Representation & $F_1\,{\uparrow}$ & $\text{AP}\,{\uparrow}$ & $F_1\,{\uparrow}$ & $\text{AP}\,{\uparrow}$ & $F_1\,{\uparrow}$ & $\text{AP}\,{\uparrow}$ \\
    \midrule
    Uniform Patch & 71.2 & 68.9 & 54.1 & 49.4 & 58.7 & 54.3 \\
    Person Crops & \underline{76.7} & \underline{75.8} & \underline{61.8} & \underline{56.6} & \underline{65.7} & \underline{61.4} \\
    \textbf{Foveal Patch (Ours)} & \textbf{78.7} & \textbf{77.4} & \textbf{63.1} & \textbf{59.4} & \textbf{67.2} & \textbf{63.7} \\
    \bottomrule
  \end{tabular}}\par
  \vspace{3pt}
  \includegraphics[width=0.88\linewidth]{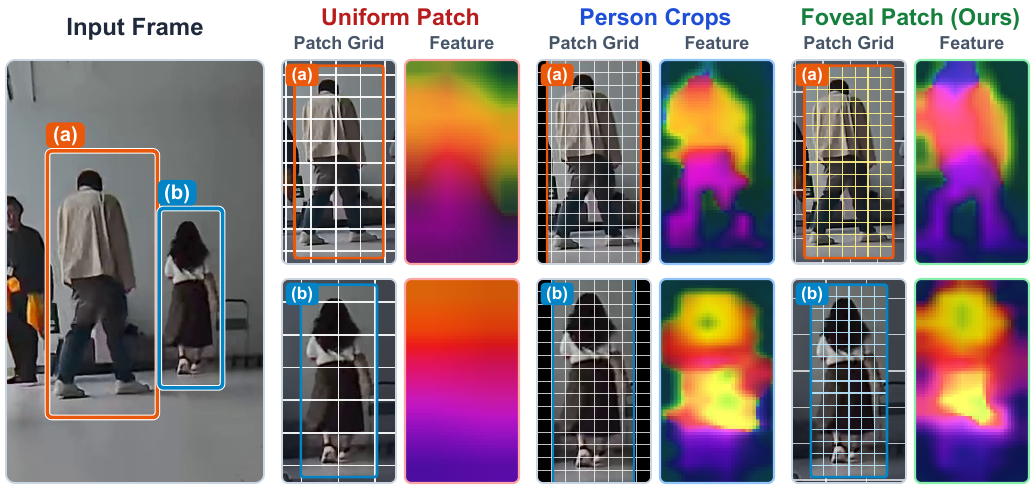}
  \vspace{-8pt}
  \captionof{figure}{\textbf{Input representations.} \emph{Uniform Patch} blurs out body structure, whereas \emph{Foveal Patch} sees more background context than \emph{Person Crops} and yields clearer body contours.}
  \label{fig:ablation_input}
  \vspace{-10pt}
\end{table}
\subsection{Main benchmark results}
\label{sec:exp:main}

\noindent\textbf{Image-based vs.\ video-based methods.}
Video carries richer identity cues than a single image and thus copes better with clothing changes.
In \cref{tab:main}, image-based methods~\cite{sbs,pstr,seas} rely on single-frame clothing appearance: their best $F_1$ is $82.6$ on same-clothes queries but only $39.3$ on clothes-change queries.
By aggregating multi-frame shape and motion cues, video-based methods~\cite{ccvid,biggergait} and \method{} raise the best clothes-change $F_1$ to $63.1$, a gain of $23.8$ points.

\smallskip\noindent\textbf{Impact of upstream tracking.}
In cascaded video methods, upstream tracking quality bottlenecks downstream identification: with the same identifier BiggerGait~\cite{biggergait}, changing only the tracker raises overall $F_1$ from $53.2$ with ByteTrack~\cite{bytetrack} to $61.7$ with BoT-SORT~\cite{botsort} and $63.6$ with TrackTrack~\cite{tracktrack}.

\smallskip\noindent\textbf{Cascaded vs.\ collaborative video methods.}
Collaborative tracking and identification handles clothing changes better than cascaded pipelines, even when another person's outfit resembles the registered one.
As shown in \cref{fig:clothes}, a person in the query video wears an outfit similar to the one in the registered sequence; the strongest cascaded baseline TrackTrack + BiggerGait~\cite{biggergait} mistakes that person for the target, whereas \method{} identifies the target in its new outfit.
Over this baseline, \method{} raises clothes-change $F_1$ from $57.6$ to \textbf{63.1}.
Overall $F_1$ rises from $63.6$ to \textbf{67.2}, with $46\%$ fewer parameters and $23\%$ fewer FLOPs.
\begin{table}[t]
  \centering
  \caption{\textbf{Ablation on cascaded vs.\ collaborative tracking and identification} on the \dataset{} test set. \emph{IDF1}: how well each person keeps one track; \emph{Purity}: how well each track contains one person.}
  \vspace{-5pt}
  \label{tab:ablation_connect}
  \setlength{\tabcolsep}{2.2pt}
  \footnotesize
  \newcommand{\dsep}{\hspace{4pt}{\color{black!50}\smash{\raisebox{-\dp\strutbox}{\vbox to \dimexpr\ht\strutbox+\dp\strutbox\relax{\leaders\vbox to 2.6pt{\hrule height 1.5pt width 0.4pt\vfill}\vfill}}}}\hspace{4pt}}
  \resizebox{\linewidth}{!}{%
  \begin{tabular}{@{}lcc@{\dsep}cccccc@{}}
    \toprule
    & \multicolumn{2}{c@{\dsep}}{Tracking} & \multicolumn{2}{c}{Same-clothes} & \multicolumn{2}{c}{Clothes-change} & \multicolumn{2}{c}{Overall} \\
    \cmidrule(lr){2-3} \cmidrule(lr){4-5} \cmidrule(lr){6-7} \cmidrule(lr){8-9}
    Setting & IDF1$\,{\uparrow}$ & Purity$\,{\uparrow}$ & $F_1\,{\uparrow}$ & $\text{AP}\,{\uparrow}$ & $F_1\,{\uparrow}$ & $\text{AP}\,{\uparrow}$ & $F_1\,{\uparrow}$ & $\text{AP}\,{\uparrow}$ \\
    \midrule
    Cascaded & 26.2 & 60.2 & 76.1 & \textbf{77.6} & 59.9 & 55.5 & 64.1 & 61.1 \\
    \textbf{Collaborative (Ours)} & \textbf{48.0} & \textbf{78.2} & \textbf{78.7} & 77.4 & \textbf{63.1} & \textbf{59.4} & \textbf{67.2} & \textbf{63.7} \\
    \bottomrule
  \end{tabular}}\par
  \vspace{5pt}
  \includegraphics[width=0.88\linewidth]{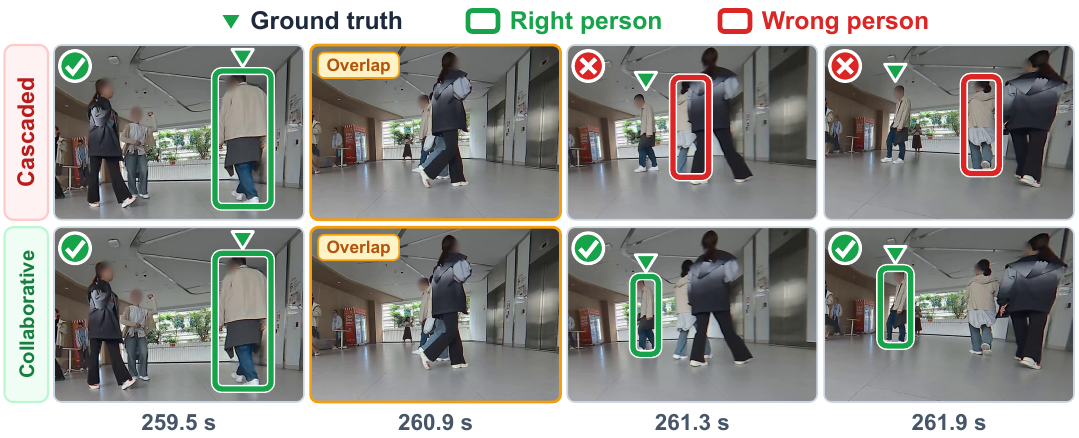}
  \vspace{-6pt}
  \captionof{figure}{\textbf{Visual comparison of the two settings in \cref{tab:ablation_connect}} before, during, and after an overlap between the target and a similarly dressed person. More examples are in the supplementary material.}
  \label{fig:ablation_connect}
  \vspace{-4pt}
\end{table}

\subsection{Ablation study}
\label{sec:exp:ablation}

\noindent\textbf{Input representations.}
To validate the effectiveness of \emph{Foveal Patch}, \cref{tab:ablation_input,fig:ablation_input} compare three inputs under identical protocols.
\emph{Uniform Patch} partitions the whole frame uniformly, so each person receives few patches and its features are blurred, trailing \emph{Foveal Patch} by $8.5$ overall $F_1$ and $9.4$ overall $\text{AP}$.
\emph{Person Crops} partition each cropped person at the patch density of our person regions, raising the information density; without the background, however, body boundaries are not precisely localized and fine details are lost.
Our \emph{Foveal Patch} assigns fine patches to people and coarse patches to the background on the whole frame, resolving both issues: it preserves clear body details and improves over \emph{Person Crops} by $1.5$ overall $F_1$ and $2.3$ overall $\text{AP}$.

\looseness=-1 \smallskip\noindent\textbf{Cascaded vs.\ collaborative tracking and identification.}
To verify the effectiveness of collaboration, \cref{tab:ablation_connect,fig:ablation_connect} compare two settings of our own model: \emph{Cascaded} decouples tracking from identification, so tracking matches short-term features only, whereas \emph{Collaborative} lets long-term identity features guide it.
In \cref{fig:ablation_connect}, after the target overlaps with a similarly dressed person in the same video, \emph{Cascaded} switches to the wrong person, whereas \emph{Collaborative} keeps the target.
In \cref{tab:ablation_connect}, \emph{Collaborative} gains $21.8$ in tracking IDF1 and $18.0$ in track purity, which raises overall $F_1$ by $3.1$ and overall $\text{AP}$ by $2.6$.
Long-term identity cues thus help locate and identify the target more accurately under occlusions and similar outfits.

\section{Conclusion}
\label{sec:conclusion}

We studied \emph{\task{} from an egocentric perspective}, requiring embodied robots to locate and identify a target user online in multi-person video streams under clothing changes, scarce usable faces, and frequent occlusions.
We introduced \textbf{\dataset{}}, a 13.4-hour quadruped-robot dataset of 202 participants (mean 4.2 outfits) with 4.92M frame-level masks and boxes, and \textbf{\framework{}}, an open-source platform benchmarking both image-based and video-based paradigms.
Enabled by \dataset{}, we investigated the upstream-downstream relationship between tracking and identification and moved from cascaded pipelines to \emph{collaborative tracking and identification} with \textbf{\method{}}, which encodes whole frames via \emph{Foveal Patch} and fuses short-term box and appearance priors with long-term identity cues so that tracking and identification mutually assist each other.
Nevertheless, scaling up data for this task remains challenging due to the high cost of densely annotating multi-person trajectories and cross-video identities.
Future work will explore leveraging unlabeled videos to reduce annotation costs~\cite{gaitssb,foundationgait} and further improving identification robustness under clothing changes and complex crowd dynamics.
\dataset{} and \framework{} will be publicly released.

{
    \small
    \bibliographystyle{ieeenat_fullname}
    \bibliography{main}
}

\end{document}